\documentclass[3p, twocolumn]{elsarticle}

\usepackage{amssymb}
\usepackage{amsmath}
\usepackage{graphicx}
\usepackage{multirow}
\usepackage{booktabs}
\usepackage{hyperref}

\makeatletter
\newcommand{\smartfigwidth}{
  \if@twocolumn
    0.9\columnwidth
  \else
    0.55\textwidth
  \fi
}
\makeatother

\makeatletter
\newcommand{\firstcolwidth}{
  \if@twocolumn
    3.4cm
  \else
    2.6cm
  \fi
}
\makeatother

\makeatletter
\@ifclasswith{elsarticle}{review}{%
  \newcommand{\firstcolwidthappendix}{2.6cm}
}{
  \newcommand{\firstcolwidthappendix}{3.4cm}
}
\makeatother

\begin{document}
\begin{frontmatter}

\title{Two Views, One Truth: Dual Visual Representation for Video Deepfake Detection}
\author{Ramita Chongcham}
\ead[url]{https://orcid.org/0009-0006-5790-4272}
\author{Xiatian Zhu\corref{cor1}}
\ead{xiatian.zhu@surrey.ac.uk}
\cortext[cor1]{Corresponding author}
\affiliation{organization={Surrey Institute for People-Centred Artificial Intelligence, Centre for Vision, Speech and Signal Processing, University of Surrey, United Kingdom}
}

\begin{abstract}

Most video deepfake detectors rely on a single pretrained backbone, chosen by domain knowledge or experience. This gives them only one visual representation of each frame. Yet backbones pretrained with different objectives capture complementary cues. We study whether combining multiple such representations improves generalisable video deepfake detection. We benchmark three fusion strategies: feature averaging, feature concatenation, and expert-based fusion. The final fusion model improves video-level detection performance. However, its optimal decision threshold varies considerably across datasets, so a fixed threshold is unreliable on unseen videos. We attribute this to frame-specific nuisances, such as occlusion, noise and low contrast, which differ between datasets. Frames from the same video share content and label, so their representations should be consistent. We therefore propose \textit{Global-Local Frames Alignment} (GLoFA), a training regulariser that aligns the token-similarity structure of paired frames. This encourages the model to rely on consistent local and global evidence. Extensive experiments on five video deepfake benchmarks show that GLoFA consistently outperforms strong single-representation alternatives and previous representation fusion methods in both accuracy and threshold stability. 

\end{abstract}


\end{frontmatter}

\section{Introduction}
\label{sec1}
    The exponential rise in deepfakes created by sophisticated AI frameworks capable of generating highly convincing human likenesses poses a severe threat across civilian, military, and cybersecurity sectors. These systems can facilitate identity fraud, disinformation, and evidence fabrication, while generating manipulated content with such precision that manual detection is difficult \cite{doloriel-et-al_2026, gazis-et-al_2026, luqman-et-al_2025, panigrahi-et-al_2025}. A recent review reported an average manual detection accuracy of 62.1\%, compared with 95.2\% for CNNs, as humans rely on visual heuristics, such as skin blurring, that generators can bypass \cite{hamed-et-al_2026}. Moreover, a review of 56 studies reported an average human deepfake detection accuracy of only 55.54\% \cite{diel-et-al_2024}. These challenges motivate the development of automated methods for deepfake detection.

    Although recent video deepfake detection methods achieve strong generalisation, they typically rely on a single pretrained backbone, such as CLIP, Perception Encoder (PE), DINOv3, BEiTv2, Siglip2, or Vanilla-ViT \cite{cui-et-al_2025, sun-et-al_2026, wang-et-al_2025, wang-et-al_2026, yermakov-et-al_2026}, selected based on domain knowledge or experience. Consequently, they provide only one visual representation of each frame. Yet backbones pretrained with different objectives capture complementary cues, while the effectiveness of combining these representations for generalisable video deepfake detection remains underexplored.

    Motivated by this gap, we investigate whether combining complementary visual representations improves detection performance. We compare three strategies for combining CLIP and V-JEPA 2.1 representations: feature averaging, feature concatenation, and expert-based fusion \cite{fang-et-al_2025}. Our final model uses an expert-based router network to estimate sample-dependent importance weights for the CLIP and V-JEPA 2.1 representations. Although this fusion improves video-level detection performance, dual-representation fusion can produce dataset-dependent decision thresholds, reducing reliability on unseen videos. We attribute this instability to dataset-specific frame nuisances, such as occlusion, noise, and low contrast. Since frames from the same video share content and labels, their representations should remain consistent despite these variations.
    
    Based on this insight, we propose \textit{Global-Local Frames Alignment (GLoFA)}, a training regulariser that aligns the token-similarity structures of paired frames from the same video. This encourages the model to rely on consistent local and global evidence despite frame-specific nuisances. We incorporate GLoFA into a detector that combines complementary visual representations using expert-based fusion. In the evaluated cross-dataset setting, the resulting GLoFA detector consistently outperforms the reproduced CLIP baseline on all five test datasets, improving detection performance and restoring EER-threshold stability compared with the corresponding expert-based fusion model without GLoFA.
    
    Our \textbf{contributions} are as follows:
    \begin{enumerate}[i]
        \item We investigate the role of visual representation combination for video deepfake detection.
        \item We propose GLoFA, a training regulariser that aligns token-similarity structures across paired frames, under the idea that frames of a video share the same story and label.
        \item Extensive evaluations on five video deepfake benchmarks validate the superiority of GLoFA over single-representation alternatives and previous representation fusion methods in both accuracy and threshold stability.
    \end{enumerate}

\section{Related Work}
\label{sec2}
    \subsection{Deepfake Detection}
    \label{subsec2_1}
    Early methods often relied on a single neural backbone. One of the earliest methods, proposed by Li et al. in 2018, used a long-term recurrent convolutional network, consisting of a CNN as a visual feature extractor, a long short-term memory recurrent neural network as a sequence-learning module, and a fully connected layer as a prediction module \cite{li-et-al_2018}. In the same year, Afchar et al. proposed a detection method using two lightweight CNNs, Meso-4 and MesoInception-4, to detect forgery traces in mesoscopic features, with each network evaluated separately \cite{afchar-et-al_2018}. In 2019, Li et al. separately leveraged four CNNs, ResNet50, ResNet101, ResNet152, and VGG16, to detect warping artefacts around manipulated faces \cite{li-et-al_2019}. Also in 2019, Rössler et al. benchmarked single CNN-based detectors individually using their proposed dataset, FaceForensics++ \cite{rössler-et-al_2019}.

    Similarly, most recent video deepfake detectors rely on a single visual representation. Forensics Adapter, proposed by Cui et al. in 2025, uses a tiny Vision Transformer alongside CLIP to detect face-blending boundaries and guide CLIP's attention towards forgery traces, while the final classification is based solely on CLIP \cite{cui-et-al_2025}. Face Security Foundation Model, proposed by Wang et al. in 2025, is a self-supervised pretraining framework that trains Vanilla-ViT using masked image modeling and instance discrimination to learn representations of real faces \cite{wang-et-al_2025}. DFD-HR, proposed by Sun et al. in 2026, adapts CLIP using a hierarchical routing strategy to capture subtle forgery cues at both the layer and token levels \cite{sun-et-al_2026}. Query-Driven Token-Level Forgery Purification, proposed by Wang et al. in 2026, is a framework that incorporates token-level features to mitigate pre-trained information bias; the authors evaluated the pretrained backbones CLIP, BEiTv2, Siglip2, DINOv3, and PE individually \cite{wang-et-al_2026}. GenD, proposed by Yermakov et al. in 2026, fine-tunes only the normalisation layers of the visual encoders CLIP, PE, and DINOv3, with each encoder evaluated separately \cite{yermakov-et-al_2026}.

    Although these methods can generalise to unseen datasets, they typically rely on a single pretrained visual backbone and therefore provide only one visual representation of each frame. Different backbones may capture complementary spatial, semantic, or temporal cues, but the effectiveness of combining their representations for deepfake detection remains underexplored. We therefore investigate the combination of complementary pretrained backbones.

\section{Methodology}
\label{sec3}
    \subsection{Analysis of the GenD Framework}
    \label{subsec3_1}
    GenD \cite{yermakov-et-al_2026} is a deepfake detection method designed to improve the generalisation of CLIP \cite{radford-et-al_2021}, PE \cite{bolya-et-al_2025}, and DINOv3 \cite{siméoni-et-al_2025} based detectors to unseen data. The authors showed that fine-tuning only the normalisation layers, together with L2 normalisation and linear classification of the CLS token, improves generalisation. They also proposed the loss formula: $L=L_{Cross-Entropy}+\alpha L_{align}+\beta L_{uniform}$, where $L_{Cross-Entropy}$ denotes the cross-entropy loss, $L_{align}$ denotes the alignment loss, $L_{uniform}$ denotes the uniformity loss, and $\alpha$ and $\beta$ denote the weights of the alignment and uniformity losses, respectively. The cross-entropy loss is calculated from the logit output of the linear binary classifier, while the alignment and uniformity losses are calculated from the L2-normalised classification token output of the L2 normalisation layer. The alignment and uniformity losses penalise large distances between positive pairs while encouraging groups of negative pairs to remain separated. These losses prevent the model from overfitting domain-specific artefacts and preserve its robustness to environmental variation, such as shadows, brightness, camera angles, and expressions. Together, these components are intended to improve generalisation to unseen data.

    \subsection{Analysis of the EMOE}
    \label{subsec3_2}
    Modality-Specific Enhanced Dynamic Emotion Experts (EMOE)'s expert-based fusion \cite{fang-et-al_2025} uses a router network to evaluate the importance of three modalities: language, vision, and acoustics. Thus, the model can learn the distribution of modality importance for each sample. The router consists of a two-layer MLP. After the first linear layer, L2 normalisation and ReLU are applied. The output of the second layer is temperature-scaled and converted into modality-importance weights using softmax. Each modality representation is then multiplied by its corresponding weight before the weighted representations are summed. Moreover, the authors utilised the unimodal representations to guide multimodal learning, a process they call unimodal distillation, to prevent the neglect of unimodal representations while prioritising multimodal representations.

    \subsection{Analysis of the GRACE}
    \label{subsec3_3}
    Gram-aligned Robustness via Adaptive Curvature Estimation (GRACE) \cite{chopra-et-al-2026} shows that fine-tuning CLIP and other Vision-Language Models (VLMs) involves a three-way trade-off between In-Distribution accuracy, Out-of-Distribution generalisation, and adversarial robustness. The authors addressed this issue by introducing two main components: Layerwise Adaptive Low-Rank Adversarial Weight Perturbation (LAR-AWP) and Gram-Volume Alignment Loss. While LAR-AWP guides optimisation towards flatter regions, avoiding sharp minima and making VLMs more robust to adversarial attacks, Gram-Volume Alignment Loss encourages consistency across clean, LAR-AWP-perturbed, and adversarially perturbed images.
    
    \subsection{Architecture Overview}
    \label{subsec3_4}
    \begin{figure*}[t]
    \centering
    \includegraphics[width=\textwidth]{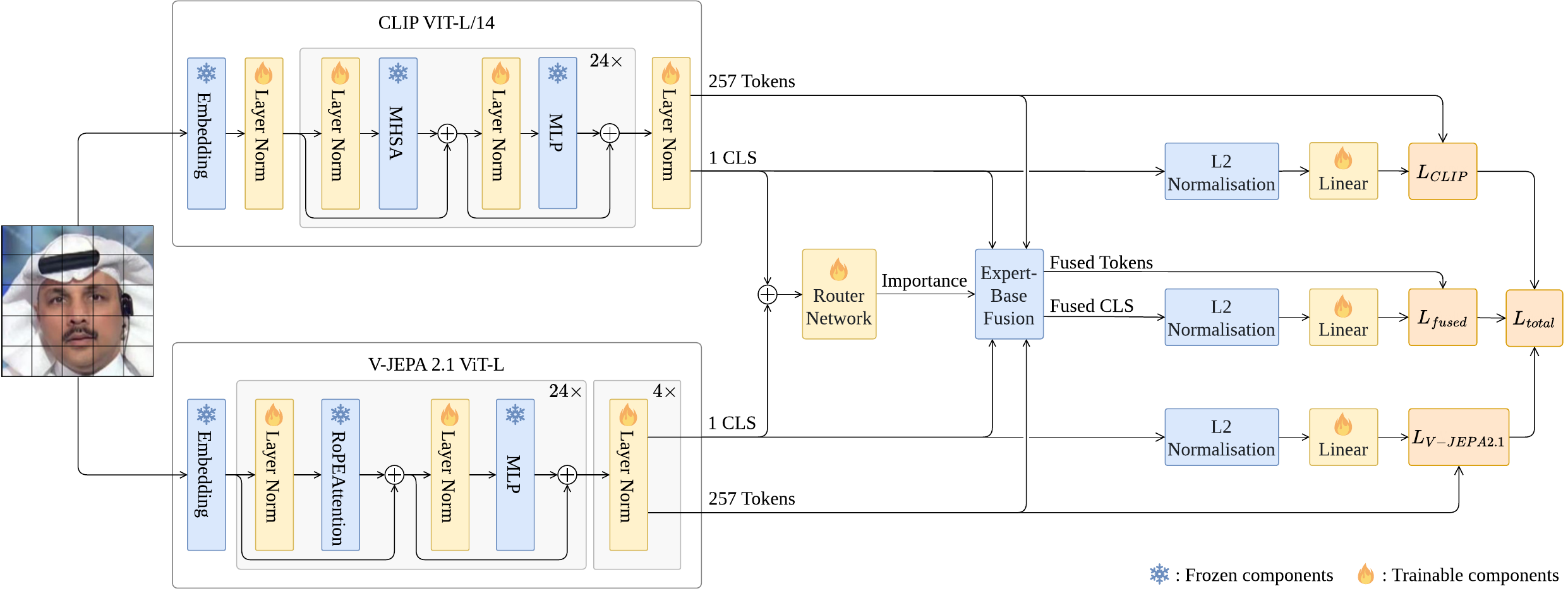}
        \caption{System architecture of the proposed GLoFA detector. GLoFA extends the GenD architecture \cite{yermakov-et-al_2026} by combining visual representations from CLIP \cite{radford-et-al_2021} and V-JEPA 2.1 \cite{mur-labadia-et-al_2026} through expert-based fusion \cite{fang-et-al_2025}. Only the normalisation layers of the visual encoders are trainable; the remaining encoder parameters are frozen. Each visual encoder produces one CLS token and 256 patch tokens, yielding 257 tokens in total. The CLS tokens from CLIP and V-JEPA 2.1 are concatenated and provided to the router network to estimate the fusion weights. These weights are then applied to the corresponding CLS tokens and 257-token sequences. $L_{CLIP}$, $L_{V-JEPA2.1}$, and $L_{fused}$ denote the classification losses for the CLIP, V-JEPA 2.1, and fused representations, respectively. $L_{total}$ denotes the combined classification loss from these three branches. The snowflake and flame symbols indicate frozen and trainable components, respectively.}
        \label{fig:architecture}
    \end{figure*}

    Based on the complementary properties of GenD \cite{yermakov-et-al_2026}, EMOE \cite{fang-et-al_2025}, and GRACE \cite{chopra-et-al-2026}, we propose the GLoFA detector, as shown in Figure~\ref{fig:architecture}. The GLoFA detector extends GenD in three ways: (i) augmenting its single visual backbone with a complementary visual encoder, (ii) applying adaptive expert-based fusion to the CLS and patch-token representations, and (iii) incorporating the Gram-Volume Alignment concept into the training objective. We retain GenD’s L2 normalisation, linear classification, alignment loss, and uniformity loss while additionally applying GLoFA regularisation. The detailed GLoFA regularisation and total-loss formulations are presented in Sections~\ref{subsec3_5} and \ref{subsec3_6}, respectively.

    GenD evaluates three pretrained visual backbones: PE \cite{bolya-et-al_2025}, CLIP \cite{radford-et-al_2021}, and DINOv3 \cite{siméoni-et-al_2025}. Although PE achieved the strongest average performance across seeds, we select CLIP because it is highlighted in the GenD framework, has a strong published Hugging Face model, and provides strong zero-shot representations \cite{yermakov-et-al_2026, radford-et-al_2021}. We pair CLIP with V-JEPA 2.1, a self-supervised predictive model designed to capture contextual and masked-region information \cite{mur-labadia-et-al_2026}. Our architecture therefore combines the complementary representations of CLIP and V-JEPA 2.1 using expert-based fusion.

    Unlike GenD, which uses a single visual representation and CLS token for classification, the GLoFA detector uses two visual encoders and retains both CLS and patch tokens. It applies expert-based fusion \cite{fang-et-al_2025} separately to the CLS token and 257 tokens, comprising one CLS token and 256 patch tokens, from CLIP and V-JEPA 2.1. The CLS tokens are concatenated and provided to the router network, which estimates sample-dependent importance weights. These weights are then applied to the corresponding CLS tokens and the 257 token sequences. Finally, the fusion module produces a fused classification token by summing the first channel of the feature-importance weights multiplied by the CLIP classification token and the second channel of the feature-importance weights multiplied by the V-JEPA 2.1 classification token. The same calculation is applied to the CLIP and V-JEPA 2.1 tokens to produce fused tokens. Following EMOE’s unimodal-distillation principle \cite{fang-et-al_2025}, we also include auxiliary classification losses for the individual CLIP and V-JEPA 2.1 representations; their weighting is defined in Section~\ref{subsec3_6}. After integration, the model has 609M total parameters and 215K trainable parameters.

    Additionally, we experiment with two other commonly used fusion strategies: feature concatenation \cite{feichtenhofer-et-al_2016, huang-et-al_2017, ronneberger-et-al_2015, szegedy-et-al_2015, yu-et-al_2018} and feature averaging \cite{caron-et-al_2021, dosovitskiy-et-al_2021, he-et-al_2022, ko-et-al_2022, marin-et-al_2023}. The fused classification token and the fused tokens of the concatenation module are produced by horizontally stacking the CLIP and V-JEPA 2.1 representations. Consequently, they have a feature dimension of 2048, while the model has 608M total parameters and 217K trainable parameters. In contrast, the fused classification token and the fused tokens of the feature-averaging module are produced by element-wise averaging the CLIP and V-JEPA 2.1 representations, respectively. Hence, they have a feature dimension of 1024, while the model has 609M total parameters and 215K trainable parameters, the same as the expert-based fusion module.

    \subsection{GLoFA Model-Training Regularization}
    \label{subsec3_5}
    \begin{figure*}[t]
    \centering
    \includegraphics[width=\textwidth]{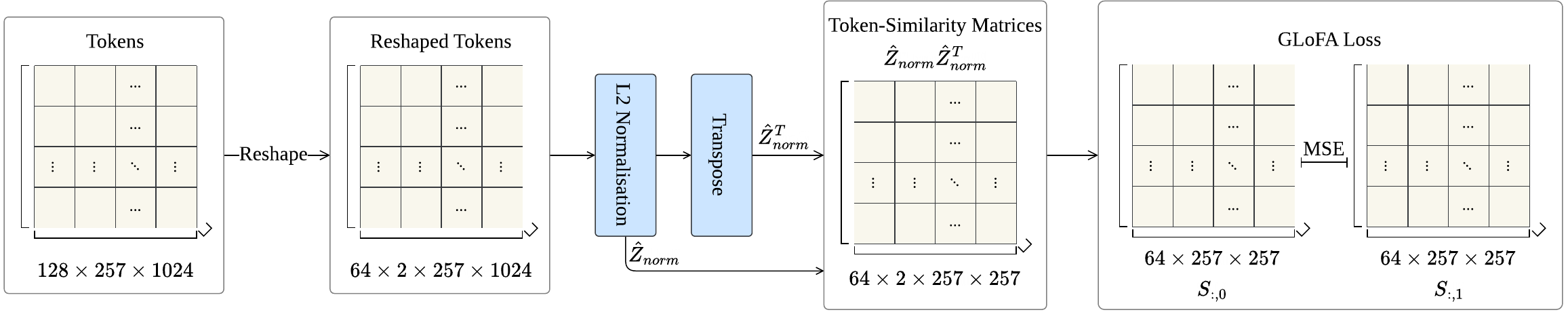}
        \caption{GLoFA regularisation. The token sequence is reshaped into 64 pairs of consecutive frames, with each frame represented by one CLS token and 256 patch tokens. After L2 normalisation, the token representations are multiplied by their transposes to obtain a $257\times257$ token-similarity matrix for each frame. GLoFA minimises the mean squared error between the similarity matrices of the two frames in each pair. The grids schematically represent the token representations and their corresponding similarity matrices. $\hat{Z}_{norm} \in \mathbb{R}^{64\times2\times257\times1024}$ is the L2-normalised tensor, $\hat{Z}_{norm}^T \in \mathbb{R}^{64\times2\times1024\times257}$ is its transpose, and $S_{:,0}, S_{:,1} \in \mathbb{R}^{64\times257\times257}$ are the similarity matrices of the first and second frames, respectively, across all 64 pairs.}
        \label{fig:GLoFA}
    \end{figure*}
    
    Inspired by the Gram-Volume Alignment Loss in GRACE \cite{chopra-et-al-2026}, we propose GLoFA, a training regulariser. Whereas GRACE aligns representations from clean, adversarially perturbed, and adversarial examples \cite{chopra-et-al-2026}, GLoFA aligns the token-similarity structures of paired frames by minimising their Mean Squared Error (MSE). First, the batch is reshaped from 128 frames into 64 pairs of two frames. Following normalisation, batched matrix multiplication is performed between the tokens and their transposes across the final two dimensions, resulting in the corresponding similarity matrices. The equation is as follows:

    \begin{equation}
        S=\hat{Z}_{norm}\hat{Z}_{norm}^T\tag{1}
    \end{equation}
    where $\hat{Z}_{norm} \in \mathbb{R}^{64\times2\times257\times1024}$ is the L2-normalised reshaped paired-token tensor, $\hat{Z}_{norm}^T \in \mathbb{R}^{64\times2\times1024\times257}$ is its transpose, and $S \in \mathbb{R}^{64\times2\times257\times257}$ contains the resulting token-similarity matrices. The MSE between the similarity matrices of the two frames in each pair is then computed, resulting in the GLoFA loss. The equation is as follows:

    \begin{equation}
        L_{GLoFA}=MSE(S_{:,0}, S_{:,1})\tag{2}
    \end{equation}
    where $S_{:,0}, S_{:,1}\in \mathbb{R}^{64\times257\times257}$ are the similarity matrices of the first and second frames, respectively, across all 64 pairs, and $L_{GLoFA}$ denotes the resulting GLoFA loss.
    
    \subsection{Loss Function}
    \label{subsec3_6}
    Following GenD \cite{yermakov-et-al_2026}, we calculate the cross-entropy loss from the logits produced by a linear classifier. The L2-normalised CLS representation is used to compute the alignment and uniformity losses. The GenD loss function is therefore a weighted sum of the cross-entropy, alignment, and uniformity losses, with a weight of 1.0 for the cross-entropy loss, a weight of 0.1 for the alignment loss, and a weight of 0.5 for the uniformity loss. We extend this objective by adding the GLoFA loss, weighted by 0.2. Thus, for each of the fused, CLIP, and V-JEPA 2.1 representations, we define the classification loss as follows:

    \begin{equation}
        L(x)=L_{CE}+\alpha L_{align}+\beta L_{uniform}+\gamma L_{GLoFA}\tag{3}
    \end{equation}
    where $L(x)$ denotes the classification loss for representation $x$; $L_{CE}$ denotes the cross-entropy loss; $L_{align}$ denotes the alignment loss; $L_{uniform}$ denotes the uniformity loss; $\alpha$ denotes the weight of the alignment loss; $\beta$ denotes the weight of the uniformity loss; and $\gamma$ denotes the weight of the GLoFA loss.
    
    Following the concept of unimodal distillation \cite{fang-et-al_2025}, our total loss combines the fused, CLIP, and V-JEPA 2.1 classification losses. Applying a loss to each visual representation prevents a representation assigned a lower weight during fusion from being ignored. Specifically, we set the fused-branch weight to 1.0 and assign equal auxiliary weights of 0.1 to the CLIP and V-JEPA 2.1 classification losses. The equation is as follows:

    \begin{equation}
        L_{total}=L_{fused}+\lambda [L_{CLIP}+L_{V-JEPA 2.1}] \tag{4}
    \end{equation}
    where $L_{total}$ denotes the total loss; $L_{fused}$, $L_{CLIP}$, and $L_{V\text{-}JEPA\,2.1}$ denote the classification losses for the fused, CLIP, and V-JEPA 2.1 representations, respectively; and $\lambda$ denotes the individual-representation loss weight.

\section{Experiments}
\label{sec4}
    
    \begin{figure}[t]
    \centering
    \includegraphics[width=\columnwidth]{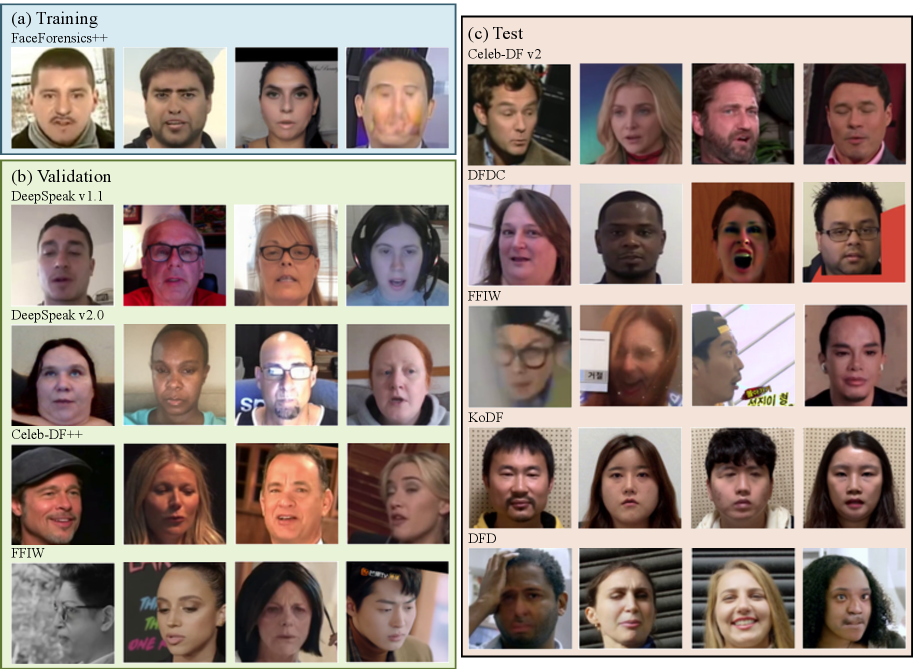}
        \caption{Randomly selected examples from the training, validation, and test sets used in our experiments. The datasets were preprocessed by the GenD authors \cite{yermakov-et-al_2026}.}
        \label{fig:datasets}
    \end{figure}

    \textbf{Datasets} 
    GenD evaluates generalisation across datasets released over multiple years. Its training set is FaceForensics++ \cite{rössler-et-al_2019}, while its validation and test protocols combine datasets from different sources and release dates \cite{yermakov-et-al_2026}.
    
    We use the preprocessed dataset splits released by the GenD authors and downloaded from the official Hugging Face repository \cite{yermakov-et-al_2026}. Ten datasets (one training dataset, four validation datasets, and five test datasets) are selected for our experiments, as illustrated in Figure~\ref{fig:datasets}. FaceForensics++ \cite{rössler-et-al_2019} is used for training. The validation sets are Celeb-DF++ \cite{li-et-al_2025}, DeepSpeak v1.1, DeepSpeak v2.0 \cite{barrington-et-al_2026}, and Face Forensics in the Wild (FFIW) \cite{zhou-et-al_2021}, while the test sets are Celeb-DF v2 (CDFv2) \cite{li-et-al_2020},  Deepfake Detection Challenge (DFDC) \cite{dolhansky-et-al_2020}, FFIW \cite{zhou-et-al_2021}, Korean DeepFake Detection Dataset (KoDF) \cite{kwon-et-al_2021}, and DeepFake Detection (DFD) \cite{dufour-et-al_2019}.
    
    To support GLoFA loss calculation, we modify only the training and validation sequences. Specifically, videos containing an odd number of frames are padded by duplicating their final frame, allowing the frames to be grouped into pairs. This procedure adds one duplicated frame to each of two fake training videos and each of 17 real validation videos, resulting in two and 17 added frames, respectively. The duplicated frames are used only for training and validating the GLoFA detector; all other experiments and test evaluations use the original frame sequences.

    \textbf{Evaluation Metrics} We use AUROC, AP, EER, TPR@FPR=5\%, and TPR@FPR=1\%. Following GenD \cite{yermakov-et-al_2026}, frame-level probabilities are averaged within each video to obtain a video-level prediction. To assess threshold stability, we report the absolute distance between the EER threshold and the default classification threshold of 0.5. We also report the mean and standard deviation of the EER thresholds across the test sets. Results for AP, TPR@FPR=5\%, and TPR@FPR=1\% are provided in~\ref{app1}.

    \textbf{Training Configuration} We apply the exact configuration described in the GenD paper \cite{yermakov-et-al_2026}. In particular, models are trained for 30 epochs with a batch size of 128 using the Adam optimiser without weight decay. We follow a cyclic cosine learning-rate policy: each 10-epoch cycle consists of one linear warm-up epoch, during which the learning rate rises from $10^{-5}$ to $3\times10^{-4}$, followed by 9 epochs during which the learning rate decays according to a cosine schedule back to $10^{-5}$. We use random seed 0 for all experiments. This seed was selected to match the seed used in the Uniformity-Alignment $\alpha$ and $\beta$ ablation experiments in the official GenD GitHub repository \cite{yermakov-et-al_2026}. The same seed and training configuration are applied to all compared models to reduce confounding effects arising from different optimisation settings.

    \subsection{Results}
    \label{subsec4_1}
    \subsubsection{AUROC}
    \label{subsec4_1_1}
    \begin{table*}[t]
        \centering
        \footnotesize
        \begin{tabular}{ p{\firstcolwidth} c c c c c c }
            \toprule
            Method                   & CDFv2             & DFDC              & FFIW              & KoDF              & DFD               & Mean              \\
            \midrule
            \midrule
            Reported CLIP \cite{yermakov-et-al_2026, radford-et-al_2021} & 94.6$\pm$0.9      & 86.4$\pm$0.4      & 91.5$\pm$1.4      & 84.9$\pm$0.6      & 96.4$\pm$0.5      & 90.8               \\
            \midrule
            Reproduced CLIP \cite{yermakov-et-al_2026, radford-et-al_2021}           & 94.8              & 84.5              & 93.0              & 82.8              & 97.4              & 90.5              \\
            V-JEPA 2.1 \cite{mur-labadia-et-al_2026} & 87.9              & 80.4              & 86.4              & 82.0              & 93.6              & 86.1              \\
            Feature Averaged                           & 94.5              & 85.5$^*$          & 90.0              & 80.2              & 95.6              & 89.2              \\
            Feature Concatenated                            & 94.3              & 84.7$^*$          & 92.0              & 79.9              & 96.5              & 89.5              \\
            Expert-Based Fused \cite{fang-et-al_2025}        & 93.9              & 83.9              & 92.8              & 80.9              & 97.1              & 89.7              \\
            Expert-Based-Fused-L                  & \textbf{95.6$^*$} & \textbf{85.6$^*$} & 93.0              & 82.2              & 97.0              & 90.7$^*$          \\
            Expert-Based-Fused-H                   & 94.8$^*$          & 85.3$^*$          & 93.3$^*$          & \textbf{82.9$^*$} & 96.9              & 90.6$^*$          \\
            \midrule
            GLoFA (ours)                              & 95.4$^*$          & 85.2$^*$          & \textbf{93.7$^*$} & 82.9$^*$          & \textbf{97.6$^*$} & \textbf{91.0$^*$} \\
            \bottomrule
        \end{tabular}
        \caption{Video-level AUROC (\%). “Reported CLIP” and “Reproduced CLIP” denote GenD with CLIP as the visual backbone, while “V-JEPA 2.1” denotes GenD with V-JEPA 2.1 as the visual backbone. Reported GenD results are seed-averaged values presented as mean$\pm$standard deviation, whereas all reproduced and proposed-model results are obtained from a single run with random seed 0. The reported GenD mean is calculated from the five displayed dataset values. The superscript ‘$^*$’ indicates an AUROC higher than that of the reproduced CLIP model. Bold denotes the highest value in each column.}
        \label{tab:AUROC}
    \end{table*}

    To assess our implementation, we reproduced the GenD model using CLIP as the visual representation. The reproduced model achieves AUROC values comparable to the reported GenD results on CDFv2, FFIW, and DFD, but performs approximately two percentage points lower on DFDC and KoDF. We followed the official source code, released datasets, dependency configuration, and hardware specification as closely as possible. However, minor environmental differences remained, including the Python version and a forced update of the wandb package. These differences may have contributed to the observed performance gap. We therefore compare V-JEPA 2.1 and the dual-representation models against our reproduced CLIP model under the same experimental setup.
    
    In addition, we experiment with the V-JEPA 2.1 visual representation model to examine how a different backbone affects classification results. However, using V-JEPA 2.1 as the visual representation results in a drop in overall performance, as indicated in Table~\ref{tab:AUROC}. Although the model achieves lower performance, its AUROC exceeds 80\% on all test datasets, which falls within the range classified as excellent discrimination \cite{hosmer-et-al_2013}.

    We also compare feature-averaged, concatenated, and expert-based-fused dual-visual-representation models. The results show that simply combining the visual representations does not improve detection performance. This may indicate that one representation is not being fully exploited during training. However, expert-based fusion achieves the highest mean AUROC among the three fusion strategies, outperforming feature concatenation and feature averaging by 0.2 and 0.5 percentage points, respectively. This suggests that weighting feature importance using the expert-based approach enhances the combination of CLIP and V-JEPA 2.1 representations. For expert-based fusion, we therefore further explore the effect of adding individual-representation losses. Adding these losses improves the final dual-representation performance, with Expert-Based-Fused-L (expert-based fused with $\lambda=0.05$) and Expert-Based-Fused-H (expert-based fused with $\lambda=0.1$) achieving mean AUROCs of 90.7\% and 90.6\%, respectively. 
    
    We further investigate the effect of GLoFA by comparing the GLoFA detector with Expert-Based-Fused-H, which does not include GLoFA regularisation. The GLoFA detector increases mean AUROC from 90.6\% to 91.0\%, corresponding to a gain of 0.4 percentage points. Moreover, compared with the reproduced CLIP baseline, GLoFA improves AUROC on all five test datasets and increases mean AUROC by 0.5 percentage points.
    
    \subsubsection{EER}
    \label{subsec4_1_2}
    \begin{table*}[t]
        \centering
        \footnotesize
        \begin{tabular}{ p{\firstcolwidth} c c c c c c }
            \toprule
            Method                   & CDFv2             & DFDC              & FFIW              & KoDF              & DFD              & Mean              \\
            \midrule
            \midrule
            Reported CLIP \cite{yermakov-et-al_2026, radford-et-al_2021} & 13.2$\pm$1.4      & 21.8$\pm$0.3      & 16.8$\pm$1.8      & 22.7$\pm$0.8      & 10.4$\pm$0.8     & 17.0               \\
            \midrule
            Reproduced CLIP \cite{yermakov-et-al_2026, radford-et-al_2021}           & 13.5              & 24.7              & 15.6              & 25.5              & 8.6              & 17.6              \\
            V-JEPA 2.1 \cite{mur-labadia-et-al_2026} & 20.9              & 27.2              & 22.1              & 25.7              & 14.2             & 22.0              \\
            Feature Averaged                           & 12.4$^*$          & \textbf{23.2$^*$} & 18.8              & 27.3              & 11.4             & 18.6              \\
            Feature Concatenated                            & 13.2$^*$          & 23.4$^*$          & 16.5              & 27.8              & 10.7             & 18.3              \\
            Expert-Based Fused \cite{fang-et-al_2025}        & 15.9              & 24.9              & 15.5$^*$          & 26.7              & 9.9              & 18.6              \\
            Expert-Based-Fused-L                  & \textbf{12.0$^*$} & 23.4$^*$          & 15.1$^*$          & 25.6              & 9.7              & 17.2$^*$          \\
            Expert-Based-Fused-H                   & 12.9$^*$          & 23.6$^*$          & \textbf{14.2$^*$} & \textbf{24.5$^*$} & 10.2             & 17.1$^*$          \\
            \midrule
            GLoFA (ours)                               & 12.8$^*$          & 23.4$^*$          & 14.5$^*$          & 24.8$^*$          & \textbf{8.0$^*$} & \textbf{16.7$^*$} \\
            \bottomrule
        \end{tabular}
        \caption{Video-level EER (\%) comparison. “Reported CLIP” and “Reproduced CLIP” denote GenD with CLIP as the visual backbone, while “V-JEPA 2.1” denotes GenD with V-JEPA 2.1 as the visual backbone. Reported GenD results are seed-averaged values presented as mean$\pm$standard deviation, whereas all reproduced and proposed-model results are obtained from a single run with random seed 0. The reported GenD mean is calculated from the five displayed dataset values. The superscript ‘$^*$’ indicates an EER lower than that of the reproduced CLIP model. Bold denotes the lowest EER in each column.}
        \label{tab:EER}
    \end{table*}

    The reproduced model with the CLIP visual representation achieves EER values close to the reported GenD results on CDFv2, FFIW, and DFD, but its EER is approximately 2.8--2.9 percentage points higher on DFDC and KoDF. As shown in Table~\ref{tab:EER}, V-JEPA 2.1, feature averaging, feature concatenation, and unweighted expert-based fusion produce higher mean EERs than the reproduced CLIP model, indicating lower overall performance under this metric. Although some of these models improve EER on individual datasets, their aggregate performance does not improve.
    
    Adding weights for the individual visual representations reduces the mean EER from 18.6\% for the unweighted expert-based-fused model to 17.2\% for Expert-Based-Fused-L and 17.1\% for Expert-Based-Fused-H. This result suggests that the auxiliary weights help the dual-representation model exploit the individual CLIP and V-JEPA 2.1 representations more effectively.

    Compared with Expert-Based-Fused-H, GLoFA reduces the mean EER from 17.1\% to 16.7\%, corresponding to a further improvement of 0.4 percentage points. GLoFA achieves the lowest mean EER across the five test datasets. Compared with the reproduced CLIP baseline, GLoFA achieves a lower EER on all five test datasets, resulting in an improvement of 0.9 percentage points in mean EER.
    
    \subsubsection{EER Threshold}
    \label{subsec4_1_3}
    \begin{figure*}[t]
    \centering
    \includegraphics[width=0.9\textwidth]{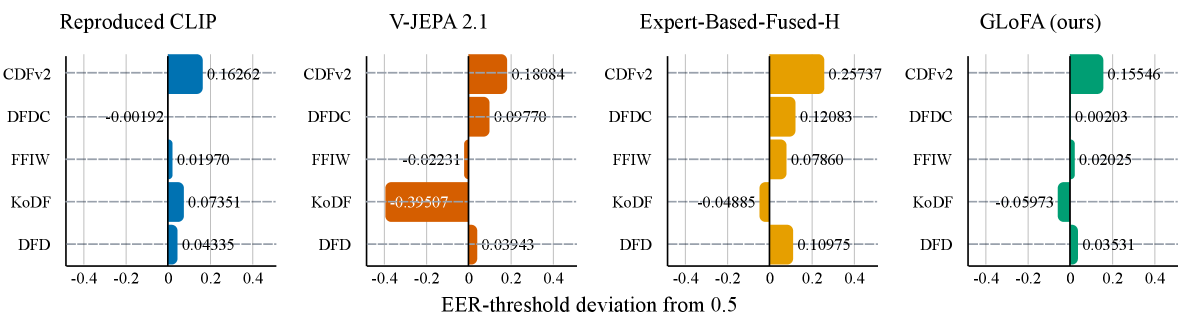}
        \caption{EER-threshold deviation from the standard classification threshold of 0.5 across the five test datasets. “Reproduced CLIP” denotes GenD with CLIP as the visual backbone, while “V-JEPA 2.1” denotes GenD with V-JEPA 2.1 as the visual backbone. The deviation is calculated as the EER threshold minus 0.5. Negative values indicate EER thresholds below 0.5, whereas positive values indicate thresholds above 0.5.}
        \label{fig:EER_threshold}
    \end{figure*}
    
    We analyse and compare the deviation of the EER threshold from the standard threshold of 0.5 for each model and dataset, as illustrated in Figure~\ref{fig:EER_threshold}. The reproduced CLIP model has relatively stable EER thresholds across the five test datasets. All deviations are below 0.2 in absolute value, and only the CDFv2 threshold deviates by more than 0.1. In contrast, V-JEPA 2.1 and the dual-representation models exhibit greater cross-dataset variation.

    Although Expert-Based-Fused-H achieves promising detection performance, its greater cross-dataset threshold variation may make deployment with a single fixed classification threshold less reliable. However, GLoFA stabilises the EER threshold of the dual-visual-representation model. Consequently, GLoFA achieves EER-threshold deviations comparable to those of the CLIP visual-representation model while delivering stronger overall detection performance than the reproduced CLIP model. Specifically, it achieves a higher mean AUROC, a lower mean EER, a lower mean absolute deviation from the standard threshold of 0.5, and a lower standard deviation of EER thresholds across the five test datasets.

    \subsection{Classification Probabilities}
    \label{subsec4_2}
    We count uncertain and high-confidence video-level classifications across the five test datasets, as shown in Table~\ref{tab:count_classification_prob}. A classification is considered uncertain when the predicted probability of either class lies between 0.48 and 0.52, and high-confidence when the predicted probability of the assigned class exceeds 0.98. Compared with the reproduced CLIP model, V-JEPA 2.1 produces substantially more high-confidence classifications, including both correct and incorrect predictions, while producing fewer uncertain classifications. Its high-confidence errors indicate a greater tendency to make incorrect predictions with strong confidence. The dual-representation models exhibit confidence patterns that differ from those of the individual backbones. In particular, Expert-Based-Fused-H produces many high-confidence predictions, including a small number of high-confidence errors, whereas GLoFA produces fewer high-confidence errors in the reported aggregate counts. 
    
    \begin{table*}[t]
        \centering
        \footnotesize
        \begin{tabular}{p{3.4cm} c c c c c c c c }
            \toprule
            \multirow{2}{10em}{Method} & \multicolumn{4}{c}{0.48 $<$ p $<$ 0.52} & \multicolumn{4}{c}{p $>$ 0.98}      \\
            \cmidrule{2-9}
                                                    & TP      & FN      & FP      & TN        & TP      & FN      & FP      & TN    \\
            \midrule
            \midrule
            Reproduced CLIP \cite{yermakov-et-al_2026, radford-et-al_2021}           & 124     & 126     & 122     & 130       & 105     & 0       & 0       & 0     \\
            V-JEPA 2.1 \cite{mur-labadia-et-al_2026} & 94      & 93      & 78      & 84        & 2,325    & 304     & 61      & 1,148  \\
            Expert-Based-Fused-H                      & 91      & 82      & 96      & 123       & 2,446    & 4       & 8       & 143   \\
            \midrule
            GLoFA (ours)                               & 98      & 96      & 114     & 120       & 460     & 0       & 0       & 0     \\
            \bottomrule
        \end{tabular}
        \caption{Counts of uncertain and high-confidence video-level classifications across the five test datasets. “Reproduced CLIP” denotes GenD with CLIP as the visual backbone, while “V-JEPA 2.1” denotes GenD with V-JEPA 2.1 as the visual backbone. Uncertain classifications satisfy 0.48 $<$ p $<$ 0.52, whereas high-confidence classifications satisfy p $>$ 0.98, where p denotes the predicted probability of the assigned class. Counts are separated into true positives (TP), false negatives (FN), false positives (FP), and true negatives (TN).}
        \label{tab:count_classification_prob}
    \end{table*}
    
    \begin{figure*}[t]
        \centering
        \includegraphics[width=0.75\textwidth]{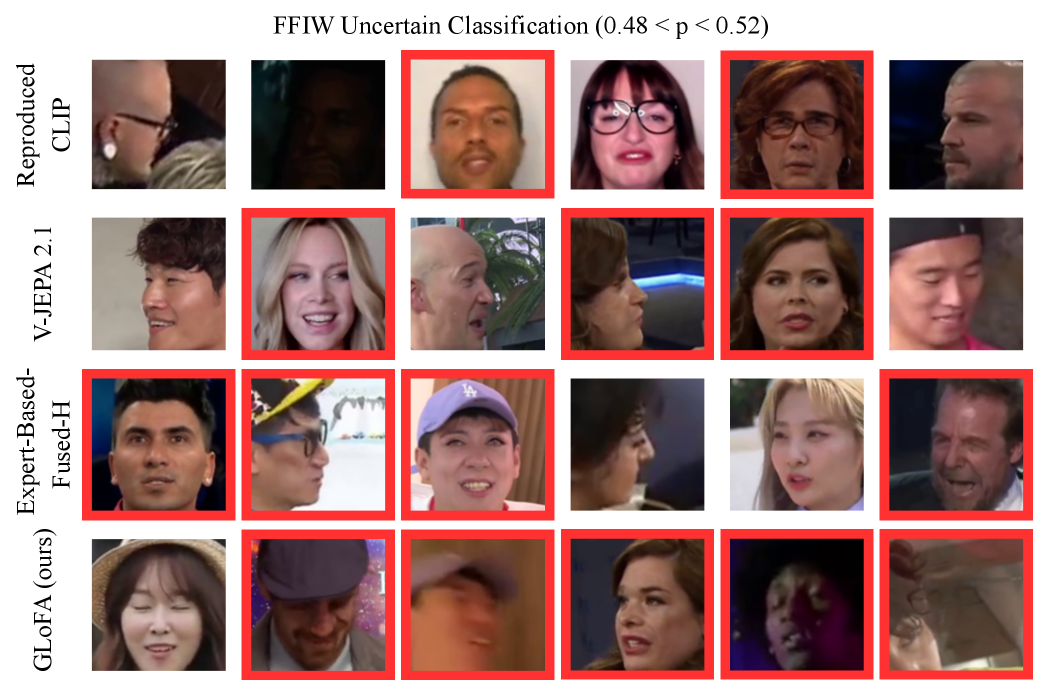}
        \caption{
        Random frame-level detection examples from the FFIW dataset \cite{zhou-et-al_2021}. “Reproduced CLIP” denotes GenD with CLIP as the visual backbone, while “V-JEPA 2.1” denotes GenD with V-JEPA 2.1 as the visual backbone. The threshold is set to 0.5$\pm$0.02. Fake examples are indicated by red bounding boxes; the remaining examples are real.}
        \label{fig:uncertain_FFIW}
    \end{figure*}
    
    \begin{figure*}[t]
        \centering
        \includegraphics[width=0.75\textwidth]{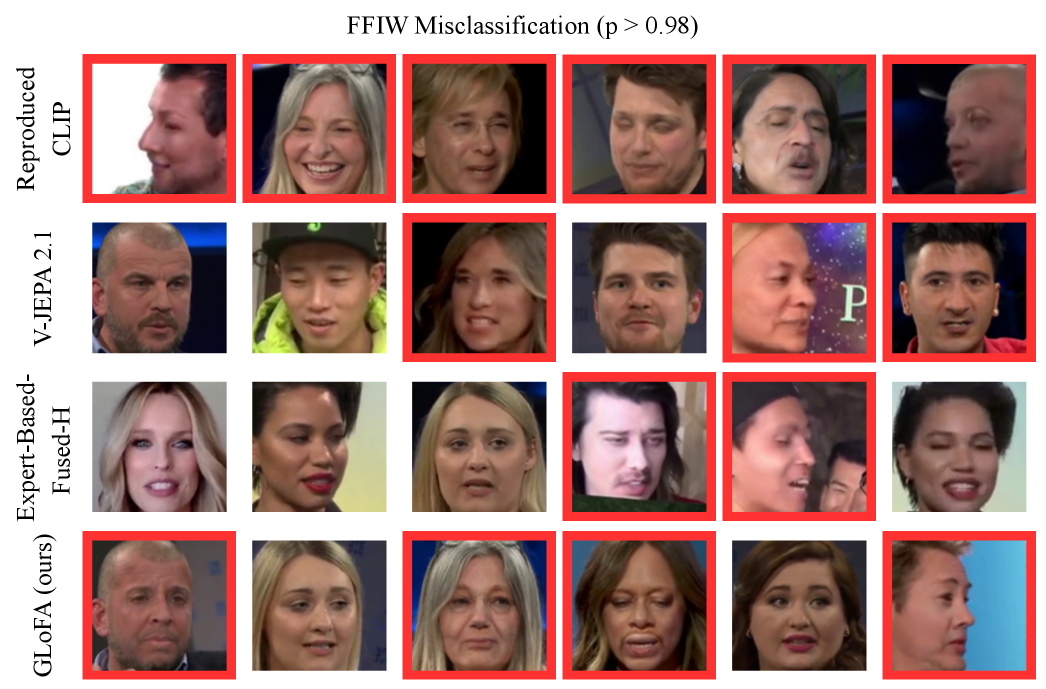}
        \caption{
        Random false frame-level detection examples from the FFIW dataset \cite{zhou-et-al_2021}. “Reproduced CLIP” denotes GenD with CLIP as the visual backbone, while “V-JEPA 2.1” denotes GenD with V-JEPA 2.1 as the visual backbone. The threshold is set to 0.98. Fake examples are indicated by red bounding boxes; the remaining examples are real.}
        \label{fig:misclassification_FFIW}
    \end{figure*}

    For qualitative analysis, we randomly select 6 uncertain frame-level classifications and 6 high-confidence frame-level misclassification examples from each dataset. We observe different patterns across datasets, as illustrated for FFIW in Figure~\ref{fig:uncertain_FFIW} and Figure~\ref{fig:misclassification_FFIW}. For CDFv2 \cite{li-et-al_2020}, most sampled frames show no visible artefacts. These examples are consistent with the possibility that the models respond to fine-grained visual artefacts rather than relying exclusively on semantic facial content. For DFDC \cite{dolhansky-et-al_2020}, the primary causes of uncertainty are occlusion, noise, cropped frames without a face, and low-contrast conditions, whereas the misclassification samples exhibit low-contrast conditions, blur, and no visible artefacts. For FFIW \cite{zhou-et-al_2021}, the sampled uncertain frames include low-contrast frames, blurred frames, frames with side faces, and cropped frames showing part of a face, whereas the misclassification samples show frames with side faces and no visible artefacts. These observations align with the patterns observed in the DFDC and CDFv2 samples. For KoDF \cite{kwon-et-al_2021}, although noise may cause some uncertainty, the remaining uncertain and misclassified samples exhibit no visible artefacts, similar to those from CDFv2. For DFD \cite{dufour-et-al_2019}, the sampled uncertain and misclassified frames contain both visible and non-visible artefacts, providing qualitative examples consistent with the hypothesis that fine-grained artefacts influence model predictions. Classification examples from CDFv2, DFDC, KoDF, and DFD are provided in~\ref{app2}.
    
    Overall, the qualitative examples suggest that both manipulation-related artefacts and frame-specific nuisances influence model predictions. Occlusion, noise, low contrast, and missing or partially visible faces may obscure discriminative cues and contribute to uncertain classifications and high-confidence errors. In addition, high-confidence errors in frames without visibly recognisable artefacts suggest that the models may rely on subtle cues that are not apparent to human observers. The variation across datasets indicates that the visual evidence available to the models is dataset-dependent, which may contribute to differences in prediction confidence and decision thresholds. These observations support the motivation for GLoFA, which encourages consistent token-similarity structures across paired frames from the same video. However, because the analysis is based on a limited qualitative sample, it does not establish a causal relationship between specific visual artefacts and model predictions.

\section{Conclusion}
\label{sec5}
    We investigated whether combining two pretrained visual backbones, CLIP and V-JEPA 2.1, within the GenD framework improves generalisable video deepfake detection. We compared three fusion strategies: feature averaging, feature concatenation, and expert-based fusion. Building on the Gram-Volume Alignment Loss in GRACE, we further proposed GLoFA, a training regulariser designed to align the token-similarity structures of paired frames. This regulariser encourages the model to rely on consistent local and global evidence across frames.

    Compared with the reproduced CLIP baseline, GLoFA consistently improves AUROC and reduces mean EER on all five test datasets. It also restores EER-threshold stability compared with the Expert-Based-Fused-H model without GLoFA, achieving a lower mean absolute deviation from the standard threshold of 0.5 and a lower standard deviation of EER thresholds across the five test datasets. These results show that combining complementary visual representations with adaptive fusion and frame-level structural regularisation can improve video deepfake detection performance while restoring threshold stability.

    This study has two main limitations. First, all experiments were conducted using a fixed random seed, so the results do not capture variation across random initialisations. Second, we evaluated only three fusion strategies---feature averaging, feature concatenation, and expert-based fusion---for combining CLIP and V-JEPA 2.1. Future work should evaluate additional visual backbones and fusion mechanisms, perform multi-seed experiments, and investigate calibration and threshold stability under broader deployment conditions.

\section{Declaration of generative AI and AI-assisted technologies in the manuscript preparation process.}
    During the preparation of this work, the authors used My AI Surrey (GPT-5.6 Luna) to assist with revising paragraphs. After using this tool/service, the authors reviewed and edited the content as needed and take full responsibility for the content of the published article.

\bibliographystyle{elsarticle-num} 
\bibliography{references}

@inproceedings{afchar-et-al_2018,
    author    = {Afchar, Darius and Nozick, Vincent and Yamagishi, Junichi and Echizen, Isao},
    booktitle = {Proceedings of the IEEE International Workshop on Information Forensics and Security}, 
    title     = {MesoNet: a Compact Facial Video Forgery Detection Network}, 
    year      = {2018},
    pages     = {1-7},
    doi       = {10.1109/WIFS.2018.8630761}
}

@inproceedings{barrington-et-al_2026,
    author    = {Barrington, Sarah and Bohacek, Maty and Farid, Hany},
    title     = {The DeepSpeak Dataset},
    booktitle = {Proceedings of the IEEE/CVF Conference on Computer Vision and Pattern Recognition Findings},
    month     = {June},
    year      = {2026},
    pages     = {1893-1902}
}

@inproceedings{bolya-et-al_2025,
    author    = {Bolya, Daniel and Huang, Po-Yao and Sun, Peize and Cho, Jang Hyun and Madotto, Andrea and Wei, Chen and Ma, Tengyu and Zhi, Jiale and Rajasegaran, Jathushan and Bangalath, Hanoona and Wang, Junke and Monteiro, Marco and Xu, Hu and Dong, Shiyu and Ravi, Nikhila and Li, Shang-Wen and Dollar, Piotr and Feichtenhofer, Christoph},
    booktitle = {Proceedings of the Annual Conference on Neural Information Processing Systems},
    doi       = {10.52202/085713-2036},
    pages     = {60884--60937},
    title     = {Perception Encoder: The best visual embeddings are not at the output of the network},
    year      = {2025}
}

@inproceedings{caron-et-al_2021,
    author    = {Caron, Mathilde and Touvron, Hugo and Misra, Ishan and J\'egou, Herv\'e and Mairal, Julien and Bojanowski, Piotr and Joulin, Armand},
    title     = {Emerging Properties in Self-Supervised Vision Transformers},
    booktitle = {Proceedings of the IEEE/CVF International Conference on Computer Vision},
    month     = {October},
    year      = {2021},
    pages     = {9650-9660}
}

@inproceedings{chopra-et-al-2026,
    author    = {Chopra, Shivang and Halbe, Shaunak and Huang, Chengyue and Maneechotesuwan, Brisa and Kira, Zsolt},
    title     = {The Geometry of Robustness: Optimizing Loss Landscape Curvature and Feature Manifold Alignment for Robust Finetuning of Vision-Language Models},
    booktitle = {Proceedings of the IEEE/CVF Conference on Computer Vision and Pattern Recognition},
    month     = {June},
    year      = {2026},
    pages     = {22133-22142}
}

@article{diel-et-al_2024,
    title     = {Human performance in detecting deepfakes: A systematic review and meta-analysis of 56 papers},
    journal   = {Computers in Human Behavior Reports},
    volume    = {16},
    pages     = {100538},
    year      = {2024},
    issn      = {2451-9588},
    doi       = {10.1016/j.chbr.2024.100538},
    author    = {Alexander Diel and Tania Lalgi and Isabel Carolin Schröter and Karl F. MacDorman and Martin Teufel and Alexander Bäuerle}
}

@misc{dolhansky-et-al_2020,
    title         = {The DeepFake Detection Challenge (DFDC) Dataset},
    author        = {Dolhansky, Brian and Bitton, Joanna and Pflaum, Ben and Lu, Jikuo and Howes, Russ and Wang, Menglin and Ferrer, Cristian Canton},
    eprint        = {2006.07397},
    archivePrefix = {arXiv},
    year          = {2020}
}

@inproceedings{dosovitskiy-et-al_2021,
    title     = {An Image is Worth 16x16 Words: Transformers for Image Recognition at Scale},
    author    = {Alexey Dosovitskiy and Lucas Beyer and Alexander Kolesnikov and Dirk Weissenborn and Xiaohua Zhai and Thomas Unterthiner and Mostafa Dehghani and Matthias Minderer and Georg Heigold and Sylvain Gelly and Jakob Uszkoreit and Neil Houlsby},
    booktitle = {Proceedings of the 9th International Conference on Learning Representations},
    year      = {2021}
}

@misc{dufour-et-al_2019,
    author      = {Nick Dufour and Andrew Gully},
    title        = {Contributing Data to Deepfake Detection Research},
    year         = {2019},
    month        = {September},
    note         = "Accessed: 2026-07-14",
    howpublished = {https://research.google/blog/contributing-data-to-deepfake-detection-research/}
}

@inproceedings{fang-et-al_2025,
    author    = {Fang, Yiyang and Huang, Wenke and Wan, Guancheng and Su, Kehua and Ye, Mang},
    title     = {EMOE: Modality-Specific Enhanced Dynamic Emotion Experts},
    booktitle = {Proceedings of the IEEE/CVF Conference on Computer Vision and Pattern Recognition},
    month     = {June},
    year      = {2025},
    pages     = {14314-14324}
}

@inproceedings{feichtenhofer-et-al_2016,
    author    = {Feichtenhofer, Christoph and Pinz, Axel and Zisserman, Andrew},
    title     = {Convolutional Two-Stream Network Fusion for Video Action Recognition},
    booktitle = {Proceedings of the IEEE Conference on Computer Vision and Pattern Recognition},
    month     = {June},
    year      = {2016}
}

@inproceedings{he-et-al_2022,
    author    = {He, Kaiming and Chen, Xinlei and Xie, Saining and Li, Yanghao and Doll\'ar, Piotr and Girshick, Ross},
    title     = {Masked Autoencoders Are Scalable Vision Learners},
    booktitle = {Proceedings of the IEEE/CVF Conference on Computer Vision and Pattern Recognition},
    month     = {June},
    year      = {2022},
    pages     = {16000-16009}
}

@book{hosmer-et-al_2013,
    title     = {Applied Logistic Regression},
    author    = {Hosmer, David W. and Lemeshow, Stanley and Sturdivant, Rodney X.},
    edition   = {3rd},
    year      = {2013},
    publisher = {John Wiley \& Sons},
    address   = {Hoboken, New Jersey},
    isbn      = {978-0-470-58247-3},
    doi       = {10.1002/9781118548387}
}

@inproceedings{huang-et-al_2017,
    author    = {Huang, Gao and Liu, Zhuang and van der Maaten, Laurens and Weinberger, Kilian Q.},
    title     = {Densely Connected Convolutional Networks},
    booktitle = {Proceedings of the IEEE Conference on Computer Vision and Pattern Recognition},
    month     = {July},
    year      = {2017}
}

@misc{ko-et-al_2022,
    title         = {Group Generalized Mean Pooling for Vision Transformer},
    author        = {Ko, Byungsoo and Kim, Han-Gyu and Heo, Byeongho and Yun, Sangdoo and Chun, Sanghyuk and Gu, Geonmo and Kim, Wonjae},
    eprint        = {2212.04114},
    archivePrefix = {arXiv},
    year          = {2022}
}

@inproceedings{kwon-et-al_2021,
    author    = {Kwon, Patrick and You, Jaeseong and Nam, Gyuhyeon and Park, Sungwoo and Chae, Gyeongsu},
    title     = {KoDF: A Large-Scale Korean DeepFake Detection Dataset},
    booktitle = {Proceedings of the IEEE/CVF International Conference on Computer Vision},
    month     = {October},
    year      = {2021},
    pages     = {10744-10753}
}

@inproceedings{li-et-al_2019,
    author    = {Li, Yuezun and Lyu, Siwei},
    title     = {Exposing DeepFake Videos By Detecting Face Warping Artifacts},
    booktitle = {Proceedings of the IEEE/CVF Conference on Computer Vision and Pattern Recognition Workshops},
    month     = {June},
    year      = {2019}
}

@inproceedings{li-et-al_2018,
    title     = {In Ictu Oculi: Exposing AI Generated Fake Face Videos by Detecting Eye Blinking},
    author    = {Li, Yuezun and Chang, Ming-Ching and Lyu, Siwei},
    booktitle = {Proceedings of the IEEE International Workshop on Information Forensics and Security},
    year      = {2018}
}

@inproceedings{li-et-al_2020,
    author    = {Li, Yuezun and Yang, Xin and Sun, Pu and Qi, Honggang and Lyu, Siwei},
    title     = {Celeb-DF: A Large-Scale Challenging Dataset for DeepFake Forensics},
    booktitle = {Proceedings of the IEEE/CVF Conference on Computer Vision and Pattern Recognition},
    month     = {June},
    year      = {2020}
}

@misc{li-et-al_2025,
    title         = {Celeb-DF++: A Large-scale Challenging Video DeepFake Benchmark for Generalizable Forensics},
    author        = {Li, Yuezun and Zhu, Delong and Cui, Xinjie and Lyu, Siwei},
    eprint        = {2507.18015},
    archivePrefix = {arXiv},
    year          = {2025}
}

@inproceedings{marin-et-al_2023,
    author    = {Marin, Dmitrii and Chang, Jen-Hao Rick and Ranjan, Anurag and Prabhu, Anish and Rastegari, Mohammad and Tuzel, Oncel},
    title     = {Token Pooling in Vision Transformers for Image Classification},
    booktitle = {Proceedings of the IEEE/CVF Winter Conference on Applications of Computer Vision},
    month     = {January},
    year      = {2023},
    pages     = {12-21}
}

@inproceedings{mur-labadia-et-al_2026,
    author    = {Lorenzo Mur-Labadia and Matthew J. Muckley and Amir Bar and Mido Assran and Koustuv Sinha and Mike Rabbat and Yann LeCun and Nicolas Ballas and Adrien Bardes},
    title     = {V-JEPA 2.1: Unlocking Dense Features in Video Self-Supervised Learning},
    booktitle = {Proceedings of the European Conference on Computer Vision},
    year      = {2026}
}

@InProceedings{radford-et-al_2021,
    title     = {Learning Transferable Visual Models From Natural Language Supervision},
    author    = {Radford, Alec and Kim, Jong Wook and Hallacy, Chris and Ramesh, Aditya and Goh, Gabriel and Agarwal, Sandhini and Sastry, Girish and Askell, Amanda and Mishkin, Pamela and Clark, Jack and Krueger, Gretchen and Sutskever, Ilya},
    booktitle = {Proceedings of the International Conference on Machine Learning},
    pages     = {8748--8763},
    year      = {2021},
    month     = {18--24 Jul}
}

@inproceedings{ronneberger-et-al_2015,
    title     = {U-net: Convolutional networks for biomedical image segmentation},
    author    = {Ronneberger, Olaf and Fischer, Philipp and Brox, Thomas},
    booktitle = {Proceedings of the International Conference on Medical Image Computing and Computer-Assisted Intervention},
    pages     = {234--241},
    year      = {2015}
}

@inproceedings{rössler-et-al_2019,
    author    = {Rössler, Andreas and Cozzolino, Davide and Verdoliva, Luisa and Riess, Christian and Thies, Justus and Nießner, Matthias},
    title     = {FaceForensics++: Learning to Detect Manipulated Facial Images},
    booktitle = {Proceedings of the IEEE/CVF International Conference on Computer Vision},
    month     = {October},
    year      = {2019}
}

@misc{siméoni-et-al_2025,
    title         = {DINOv3},
    author        = {Oriane Siméoni and Huy V. Vo and Maximilian Seitzer and Federico Baldassarre and Maxime Oquab and Cijo Jose and Vasil Khalidov and Marc Szafraniec and Seungeun Yi and Michaël Ramamonjisoa and Francisco Massa and Daniel Haziza and Luca Wehrstedt and Jianyuan Wang and Timothée Darcet and Théo Moutakanni and Leonel Sentana and Claire Roberts and Andrea Vedaldi and Jamie Tolan and John Brandt and Camille Couprie and Julien Mairal and Hervé Jégou and Patrick Labatut and Piotr Bojanowski},
    year          = {2025},
    archivePrefix = {arXiv},
    eprint        = {2508.10104}
}

@inproceedings{sun-et-al_2026,
    author    = {Sun, Jiamu and Yan, Zhiyuan and Zhang, Ke-Yue and Yao, Taiping and Ding, Shouhong},
    title     = {DFD-HR: Generalizable Deepfake Detection via Hierarchical Routing Learning},
    booktitle = {Proceedings of the IEEE/CVF Conference on Computer Vision and Pattern Recognition},
    month     = {June},
    year      = {2026},
    pages     = {13984-13995}
}

@inproceedings{szegedy-et-al_2015,
    author    = {Szegedy, Christian and Liu, Wei and Jia, Yangqing and Sermanet, Pierre and Reed, Scott and Anguelov, Dragomir and Erhan, Dumitru and Vanhoucke, Vincent and Rabinovich, Andrew},
    title     = {Going Deeper With Convolutions},
    booktitle = {Proceedings of the IEEE Conference on Computer Vision and Pattern Recognition},
    month     = {June},
    year      = {2015}
}

@inproceedings{wang-et-al_2026,
    author    = {Wang, Changshuo and Wang, Jiangming and Zhang, Ke-Yue and Yao, Taiping and Ding, Shouhong and Wang, Shunli and Yi, Ran and Ma, Lizhuang},
    title     = {Beyond [CLS] Token: Query-Driven Token-Level Forgery Purification for Generalizable Deepfake Detection},
    booktitle = {Proceedings of the IEEE/CVF Conference on Computer Vision and Pattern Recognition},
    month     = {June},
    year      = {2026},
    pages     = {42922-42931}
}

@inproceedings{yermakov-et-al_2026,
    author    = {Yermakov, Andrii and Cech, Jan and Matas, Jiri and Fritz, Mario},
    title     = {Deepfake Detection that Generalizes Across Benchmarks},
    booktitle = {Proceedings of the IEEE/CVF Winter Conference on Applications of Computer Vision},
    month     = {March},
    year      = {2026},
    pages     = {773-783}
}

@InProceedings{yu-et-al_2018,
    author = {Yu, Fisher and Wang, Dequan and Shelhamer, Evan and Darrell, Trevor},
    title = {Deep Layer Aggregation},
    booktitle = {Proceedings of the IEEE Conference on Computer Vision and Pattern Recognition},
    month = {June},
    year = {2018}
}

@inproceedings{zhou-et-al_2021,
    author    = {Zhou, Tianfei and Wang, Wenguan and Liang, Zhiyuan and Shen, Jianbing},
    title     = {Face Forensics in the Wild},
    booktitle = {Proceedings of the IEEE/CVF Conference on Computer Vision and Pattern Recognition},
    month     = {June},
    year      = {2021},
    pages     = {5778-5788}
}

@article{panigrahi-et-al_2025,
    author = {Panigrahi, Basanta and Mishra, Siba and Samal, Chinmay},
    year = {2025},
    month = {08},
    pages = {555-564},
    title = {Deepfake Detection Using Deep Learning: A Review},
    volume = {26},
    journal = {Advances in Research},
    doi = {10.9734/air/2025/v26i41435}
}

@inproceedings{luqman-et-al_2025,
    author = {Luqman, Alka and Chattopadhyay, Anupam and Soumik, Mondal and Dewangan, Purushottam and Pingale, Sagar},
    title = {Scalable and Accurate Deepfake Detection},
    booktitle = {Proceedings of the 1st ACM Workshop on Deepfake, Deception, and Disinformation Security},
    year = {2025},
    isbn = {9798400719028},
    publisher = {Association for Computing Machinery},
    doi = {10.1145/3733813.3764372},
    pages = {40–43}
}

@article{doloriel-et-al_2026,
  author = {Doloriel, Chandler Timm C. and Ullah, Habib and Liland, Kristian Hovde and Al Machot, Fadi and Cheung, Ngai-Man},
  title = {Towards Sustainable Universal Deepfake Detection with Frequency-Domain Masking},
  year = {2026},
  publisher = {Association for Computing Machinery},
  issn = {1551-6857},
  doi = {10.1145/3797266},
  journal = {ACM Trans. Multimedia Comput. Commun. Appl.},
}

@article{gazis-et-al_2026,
    author = {Gazis, Alexandros and Karypidis, Efstathios and Santamouri, Kleanthi and Vavouras, Theodoros and Mastorakis, Nikos E. and Pappas, Stylianos},
    title = {Deepfakes and Synthetic Media: Generation, Detection, and Governance},
    journal = {Encyclopedia},
    volume = {6},
    year = {2026},
    issn = {2673-8392},
    doi = {10.3390/encyclopedia6080165}
}

@article{hamed-et-al_2026,
    title = {Deep-fake detection of digital misinformation over social media: a comprehensive review},
    journal = {Array},
    volume = {31},
    pages = {101086},
    year = {2026},
    issn = {2590-0056},
    doi = {https://doi.org/10.1016/j.array.2026.101086},
    author = {Haiam Hamed and Hesham A. Hefny}
}

@inproceedings{cui-et-al_2025,
    author    = {Cui, Xinjie and Li, Yuezun and Luo, Ao and Zhou, Jiaran and Dong, Junyu},
    title     = {Forensics Adapter: Adapting CLIP for Generalizable Face Forgery Detection},
    booktitle = {Proceedings of the IEEE/CVF Conference on Computer Vision and Pattern Recognition},
    month     = {June},
    year      = {2025},
    pages     = {19207-19217}
}

@inproceedings{wang-et-al_2025,
    author    = {Wang, Gaojian and Lin, Feng and Wu, Tong and Liu, Zhenguang and Ba, Zhongjie and Ren, Kui},
    title     = {FSFM: A Generalizable Face Security Foundation Model via Self-Supervised Facial Representation Learning},
    booktitle = {Proceedings of the IEEE/CVF Conference on Computer Vision and Pattern Recognition},
    month     = {June},
    year      = {2025},
    pages     = {24364-24376}
}

\clearpage
\onecolumn
\appendix
\section{Result Tables}
\label{app1}
    \begin{table}[!ht]
        \centering
        \footnotesize
        \begin{tabular}{ p{\firstcolwidthappendix} c c c c c c }
            \toprule
            Method                    & CDFv2             & DFDC              & FFIW              & KoDF              & DFD               & Mean              \\
            \midrule
            \midrule
            Reported CLIP \cite{yermakov-et-al_2026, radford-et-al_2021} & 94.3$\pm$0.9      & 86.1$\pm$0.5      & 91.5$\pm$1.4      & 74.6$\pm$0.5      & 88.8$\pm$1.5      & 87.0               \\
            \midrule
            Reproduced CLIP \cite{yermakov-et-al_2026, radford-et-al_2021}            & 93.7              & 84.6              & 93.2              & 77.1              & 90.8              & 87.9              \\
            V-JEPA 2.1 \cite{mur-labadia-et-al_2026}  & 86.5              & 79.9              & 86.4              & 76.5              & 84.5              & 82.8              \\
            Feature Averaged                            & 94.0$^*$          & 85.6$^*$          & 90.2              & 74.7              & 86.9              & 86.3              \\
            Feature Concatenated                             & 93.3              & 84.7$^*$          & 92.2              & 74.3              & 90.4              & 87.0              \\
            Expert-Based Fused \cite{fang-et-al_2025}         & 93.6              & 83.8              & 92.9              & 74.9              & \textbf{91.7$^*$} & 87.4              \\
            Expert-Based-Fused-L                   & \textbf{95.0$^*$} & \textbf{85.8$^*$} & 93.1              & 76.6              & 90.3              & 88.2$^*$          \\
            Expert-Based-Fused-H                    & 94.1$^*$          & 85.3$^*$          & 93.4$^*$          & \textbf{77.8$^*$} & 90.9$^*$          & 88.3$^*$          \\
            \midrule
            GLoFA (ours)                   & 94.8$^*$          & 85.2$^*$          & \textbf{93.9$^*$} & 76.9              & 91.6$^*$          & \textbf{88.5$^*$} \\
            \bottomrule
        \end{tabular}
        \caption{Video-level AP (\%). “Reported CLIP” and “Reproduced CLIP” denote GenD with CLIP as the visual backbone, while “V-JEPA 2.1” denotes GenD with V-JEPA 2.1 as the visual backbone. Reported GenD results are seed-averaged values presented as mean$\pm$standard deviation, whereas all reproduced and proposed-model results are obtained from a single run with random seed 0. The reported GenD mean is calculated from the five displayed dataset values. The superscript ‘$^*$’ indicates an AP higher than that of the reproduced CLIP model. Bold denotes the highest value in each column.}
        \label{tab:AP}
    \end{table}
    
    The reproduced CLIP model achieves AP values close to the reported GenD results on CDFv2, FFIW, KoDF, and DFD, but approximately 1.5 percentage points lower on DFDC. V-JEPA 2.1, feature averaging, feature concatenation, and expert-based fusion achieve lower mean AP than the reproduced CLIP baseline. Adding auxiliary weights increases mean AP from 87.4\% for unweighted expert-based fusion to 88.2\% for Expert-Based-Fused-L and 88.3\% for Expert-Based-Fused-H. GLoFA further increases mean AP to 88.5\%, achieving the highest mean AP and improving over the reproduced CLIP baseline by 0.6 percentage points.

    \begin{table}[!ht]
        \centering
        \footnotesize
        \begin{tabular}{ p{\firstcolwidthappendix} c c c c c c }
            \toprule
            Method                    & CDFv2             & DFDC              & FFIW              & KoDF              & DFD               & Mean              \\
            \midrule
            \midrule
            Reported CLIP \cite{yermakov-et-al_2026, radford-et-al_2021} & 68.8$\pm$0.8      & 50.6$\pm$0.8      & 62.6$\pm$0.8      & 69.0$\pm$1.0      & 80.9$\pm$1.1      & 66.4               \\
            \midrule
            Reproduced CLIP \cite{yermakov-et-al_2026, radford-et-al_2021}            & 69.1              & 51.0              & 67.3              & 59.4              & 89.1              & 67.2              \\
            V-JEPA 2.1 \cite{mur-labadia-et-al_2026}  & 70.9$^*$          & 47.3              & 62.5              & 59.0              & 86.1              & 65.2              \\
            Feature Averaged                            & 74.1$^*$          & 48.3              & 58.7              & 57.3              & 81.1              & 63.9              \\
            Feature Concatenated                             & 67.6              & 49.0              & 66.9              & 56.5              & 81.1              & 64.2              \\
            Expert-Based Fused \cite{fang-et-al_2025}         & 72.1$^*$          & 46.0              & 66.5              & \textbf{60.9$^*$} & 85.9              & 66.3              \\
            Expert-Based-Fused-L                   & 76.5$^*$          & 50.6              & 66.8              & 58.5              & 85.5              & 67.6$^*$          \\
            Expert-Based-Fused-H                    & 72.9$^*$          & 50.6              & 68.7$^*$          & 59.4              & 84.5              & 67.2$^*$          \\
            \midrule
            GLoFA (ours)                                & \textbf{76.8$^*$} & \textbf{51.6$^*$} & \textbf{69.9$^*$} & 59.9$^*$          & \textbf{90.6$^*$} & \textbf{69.8$^*$} \\
            \bottomrule
        \end{tabular}
        \caption{Video-level TPR@FPR=5\% (\%). “Reported CLIP” and “Reproduced CLIP” denote GenD with CLIP as the visual backbone, while “V-JEPA 2.1” denotes GenD with V-JEPA 2.1 as the visual backbone. Reported GenD results are seed-averaged values presented as mean$\pm$standard deviation, whereas all reproduced and proposed-model results are obtained from a single run with random seed 0. The reported GenD mean is calculated from the five displayed dataset values. The superscript ‘$^*$’ indicates a TPR@FPR=5\% higher than that of the reproduced CLIP model. Bold denotes the highest value in each column.}
        \label{tab:TPR@FPR=5}
    \end{table}

    The reproduced CLIP model achieves TPR@FPR=5\% values close to the reported GenD results on CDFv2 and DFDC, higher values on FFIW and DFD, and a value approximately 9.6 percentage points lower on KoDF. V-JEPA 2.1, feature averaging, feature concatenation, and expert-based fusion achieve lower mean TPR@FPR=5\% than the reproduced CLIP baseline. Adding auxiliary weights increases the mean from 66.3\% for unweighted expert-based fusion to 67.6\% for Expert-Based-Fused-L and 67.2\% for Expert-Based-Fused-H. GLoFA achieves the highest mean TPR@FPR=5\% at 69.8\%, improving over the reproduced CLIP baseline on all five test datasets.

    \begin{table}[!ht]
        \centering
        \footnotesize
        \begin{tabular}{ p{\firstcolwidthappendix} c c c c c c }
            \toprule
            Method                    & CDFv2             & DFDC              & FFIW              & KoDF              & DFD               & Mean              \\
            \midrule
            \midrule
            Reported CLIP \cite{yermakov-et-al_2026, radford-et-al_2021} & 37.9$\pm$10.4     & 30.4$\pm$0.1      & 38.0$\pm$2.6      & 60.7$\pm$0.7      & 72.3$\pm$2.0      & 47.9               \\
            \midrule
            Reproduced CLIP \cite{yermakov-et-al_2026, radford-et-al_2021}            & 45.3              & 30.9              & 50.2              & 52.3              & 77.9              & 51.3              \\
            V-JEPA 2.1 \cite{mur-labadia-et-al_2026}  & 38.2              & 28.0              & 36.4              & \textbf{53.6$^*$} & 74.1              & 46.1              \\
            Feature Averaged                            & 44.1              & 34.4$^*$          & 34.2              & 52.4$^*$          & 68.0              & 46.6              \\
            Feature Concatenated                             & 42.1              & 27.9              & 41.0              & 51.0              & 65.5              & 45.5              \\
            Expert-Based Fused \cite{fang-et-al_2025}         & 55.9$^*$          & 28.0              & 45.7              & 50.6              & 77.1              & 51.5$^*$          \\
            Expert-Based-Fused-L                   & 49.4$^*$          & 32.4$^*$          & 41.8              & 49.4              & 74.8              & 49.6              \\
            Expert-Based-Fused-H                    & 48.8$^*$          & 32.6$^*$          & 41.8              & 47.3              & 72.5              & 48.6              \\
            \midrule
            GLoFA (ours)                                & \textbf{55.9$^*$} & \textbf{34.6$^*$} & 50.1              & 51.5              & 75.2              & \textbf{53.5$^*$} \\
            \bottomrule
        \end{tabular}
        \caption{Video-level TPR@FPR=1\% (\%). “Reported CLIP” and “Reproduced CLIP” denote GenD with CLIP as the visual backbone, while “V-JEPA 2.1” denotes GenD with V-JEPA 2.1 as the visual backbone. Reported GenD results are seed-averaged values presented as mean$\pm$standard deviation, whereas all reproduced and proposed-model results are obtained from a single run with random seed 0. The reported GenD mean is calculated from the five displayed dataset values. The superscript ‘$^*$’ indicates a TPR@FPR=1\% higher than that of the reproduced CLIP model. Bold denotes the highest value in each column.}
        \label{tab:TPR@FPR=1}
    \end{table}

    The reproduced CLIP model achieves a TPR@FPR=1\% on CDFv2 within the reported GenD standard deviation, a comparable value on DFDC, higher values on FFIW and DFD, and a value approximately 8.4 percentage points lower on KoDF. V-JEPA 2.1, feature averaging, and feature concatenation achieve lower mean TPR@FPR=1\% than the reproduced CLIP baseline. Expert-based fusion slightly increases the mean to 51.5\%, while auxiliary weights reduce it to 49.6\% for Expert-Based-Fused-L and 48.6\% for Expert-Based-Fused-H, despite improving performance on DFDC. GLoFA achieves the highest mean TPR@FPR=1\% at 53.5\%, improving over Expert-Based-Fused-H by 4.9 percentage points and over the reproduced CLIP baseline by 2.2 percentage points.

\clearpage
\section{Classification Probabilities}
\label{app2}
    \begin{figure}[!ht]
        \centering
        \includegraphics[width=0.75\textwidth]{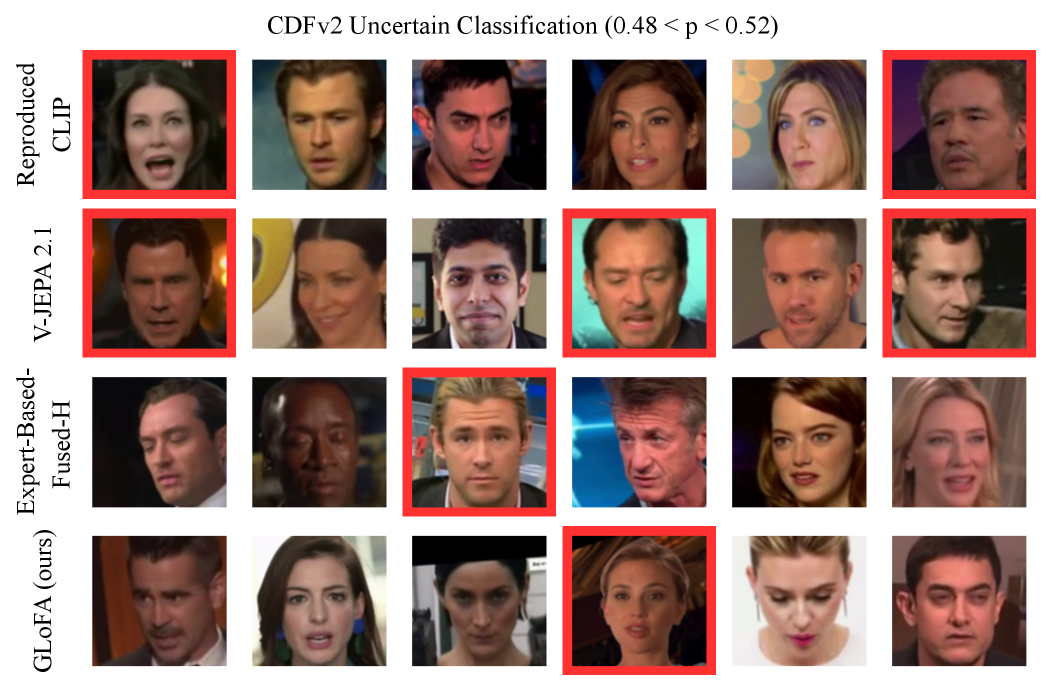}
        \caption{
        Random frame-level detection examples from the CDFv2 dataset \cite{li-et-al_2020}. “Reproduced CLIP” denotes GenD with CLIP as the visual backbone, while “V-JEPA 2.1” denotes GenD with V-JEPA 2.1 as the visual backbone. The threshold is set to 0.5$\pm$0.02. Fake examples are indicated by red bounding boxes; the remaining examples are real.}
        \label{fig:uncertain_CDFv2}
    \end{figure}
    
    \begin{figure}[!ht]
        \centering
        \includegraphics[width=0.75\textwidth]{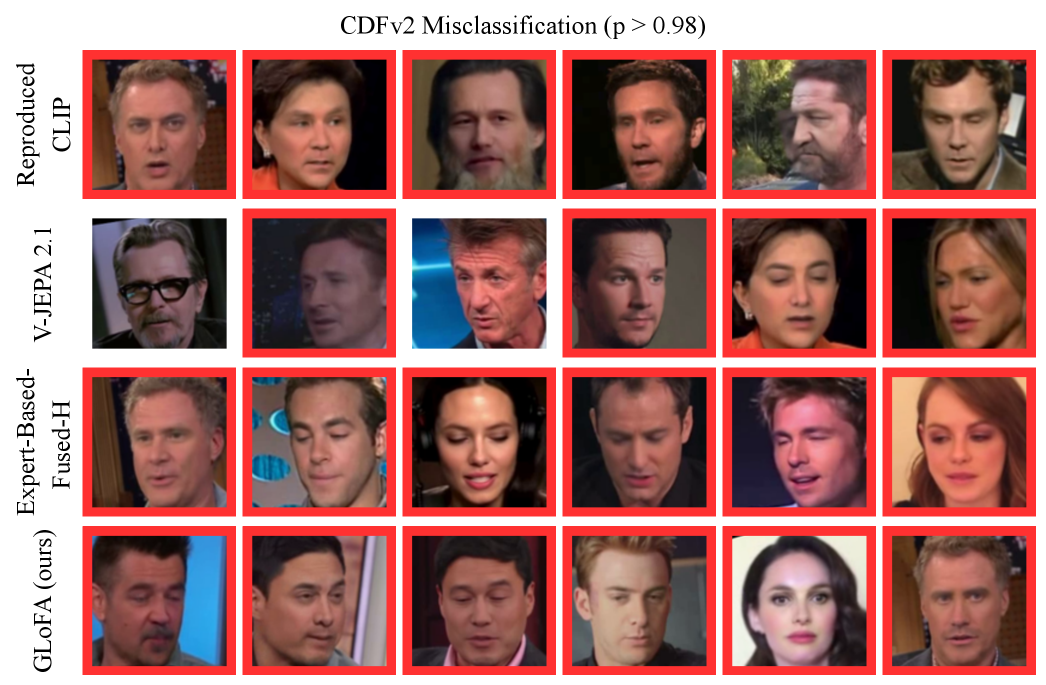}
        \caption{
        Random false frame-level detection examples from the CDFv2 dataset \cite{li-et-al_2020}. “Reproduced CLIP” denotes GenD with CLIP as the visual backbone, while “V-JEPA 2.1” denotes GenD with V-JEPA 2.1 as the visual backbone. The threshold is set to 0.98. Fake examples are indicated by red bounding boxes; the remaining examples are real.}
        \label{fig:misclassification_CDFv2}
    \end{figure}

    \begin{figure}[t]
    \centering
    \includegraphics[width=0.75\textwidth]{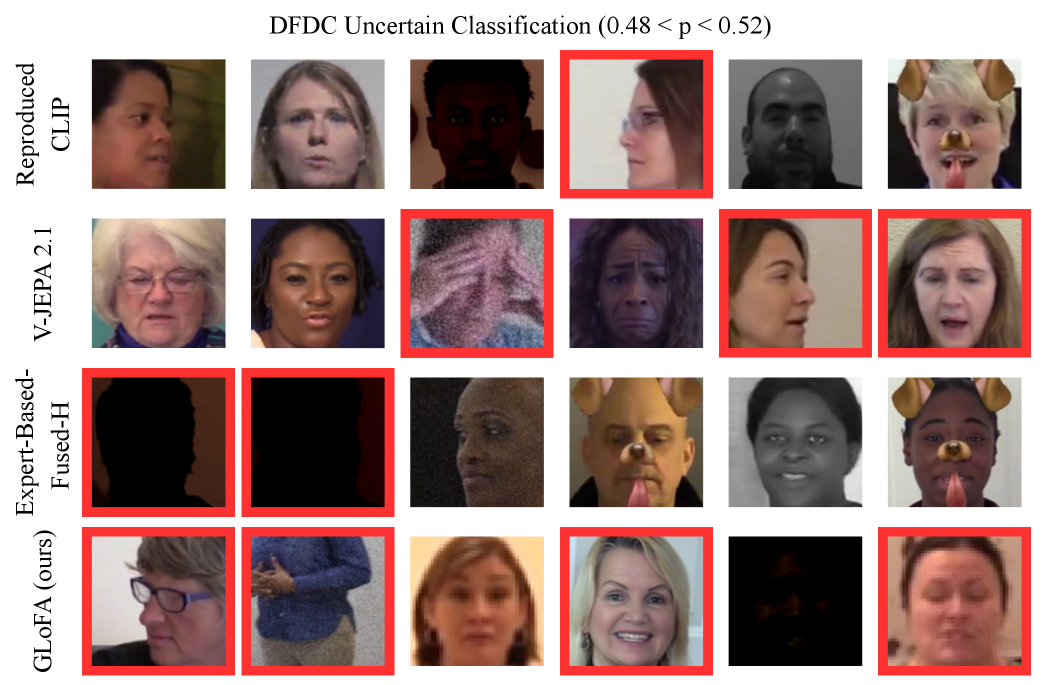}
        \caption{Random frame-level detection examples from the DFDC dataset \cite{dolhansky-et-al_2020}. “Reproduced CLIP” denotes GenD with CLIP as the visual backbone, while “V-JEPA 2.1” denotes GenD with V-JEPA 2.1 as the visual backbone. The threshold is set to 0.5$\pm$0.02. Fake examples are indicated by red bounding boxes; the remaining examples are real.}
        \label{fig:uncertain_DFDC}
    \end{figure}
    
    \begin{figure}[t]
    \centering
    \includegraphics[width=0.75\textwidth]{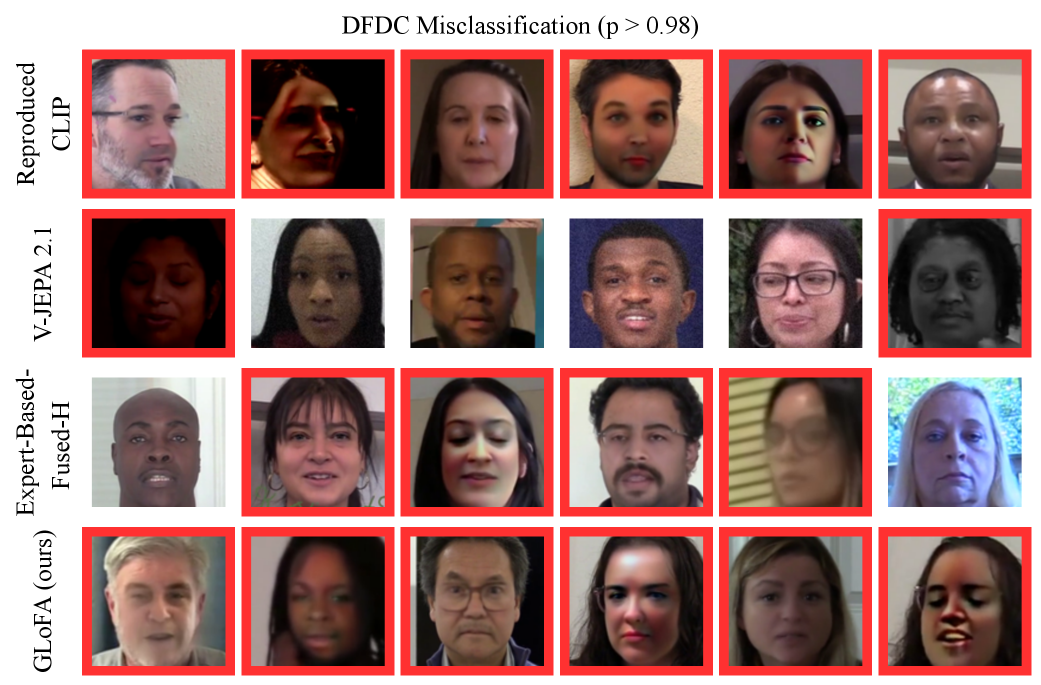}
        \caption{Random false frame-level detection examples from the DFDC dataset \cite{dolhansky-et-al_2020}. “Reproduced CLIP” denotes GenD with CLIP as the visual backbone, while “V-JEPA 2.1” denotes GenD with V-JEPA 2.1 as the visual backbone. The threshold is set to 0.98. Fake examples are indicated by red bounding boxes; the remaining examples are real.}
        \label{fig:misclassification_DFDC}
    \end{figure}

    \begin{figure}[!ht]
        \centering
        \includegraphics[width=0.75\textwidth]{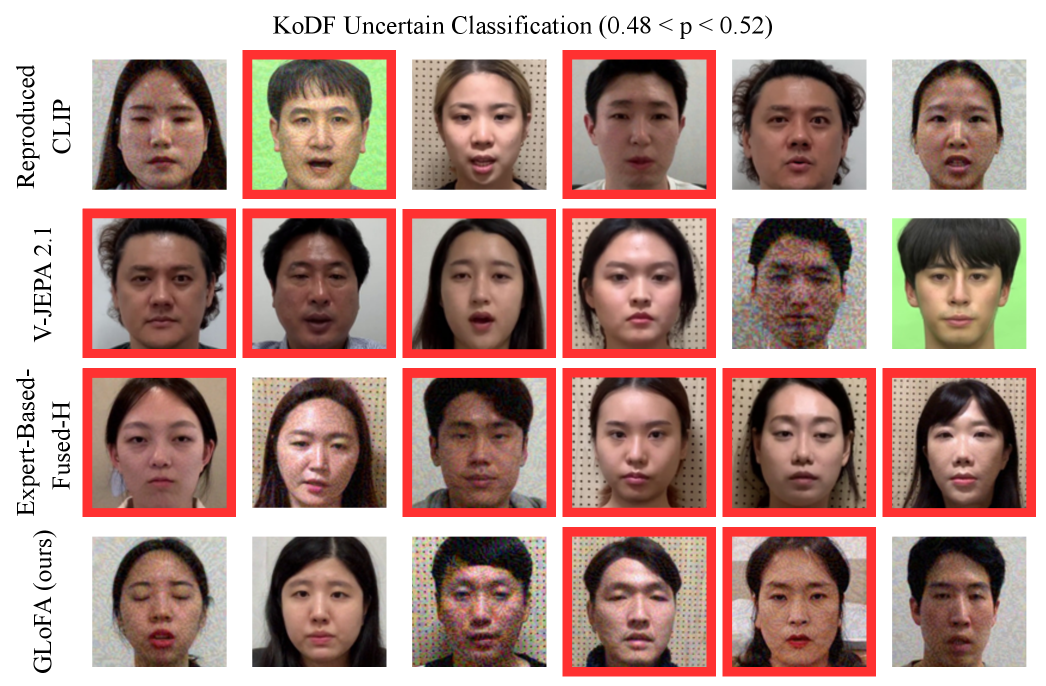}
        \caption{
        Random frame-level detection examples from the KoDF dataset \cite{kwon-et-al_2021}. “Reproduced CLIP” denotes GenD with CLIP as the visual backbone, while “V-JEPA 2.1” denotes GenD with V-JEPA 2.1 as the visual backbone. The threshold is set to 0.5$\pm$0.02. Fake examples are indicated by red bounding boxes; the remaining examples are real.}
        \label{fig:uncertain_KoDF}
    \end{figure}
    
    \begin{figure}[!ht]
        \centering
        \includegraphics[width=0.75\textwidth]{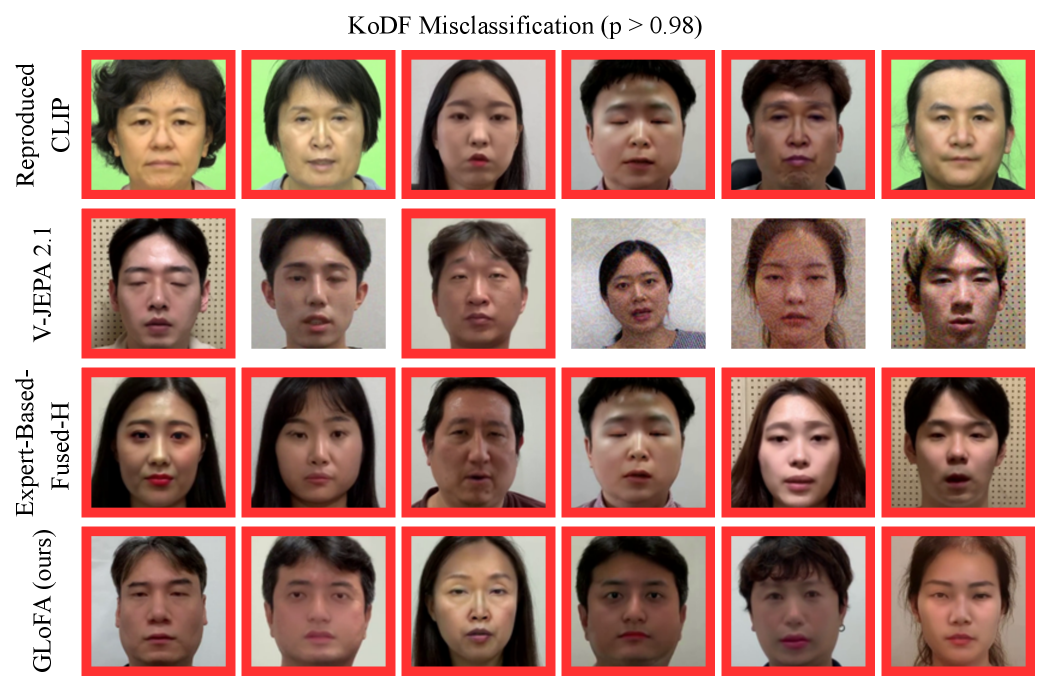}
        \caption{
        Random false frame-level detection examples from the KoDF dataset \cite{kwon-et-al_2021}. “Reproduced CLIP” denotes GenD with CLIP as the visual backbone, while “V-JEPA 2.1” denotes GenD with V-JEPA 2.1 as the visual backbone. The threshold is set to 0.98. Fake examples are indicated by red bounding boxes; the remaining examples are real.}
        \label{fig:misclassification_KoDF}
    \end{figure}

    \begin{figure}[!ht]
        \centering
        \includegraphics[width=0.75\textwidth]{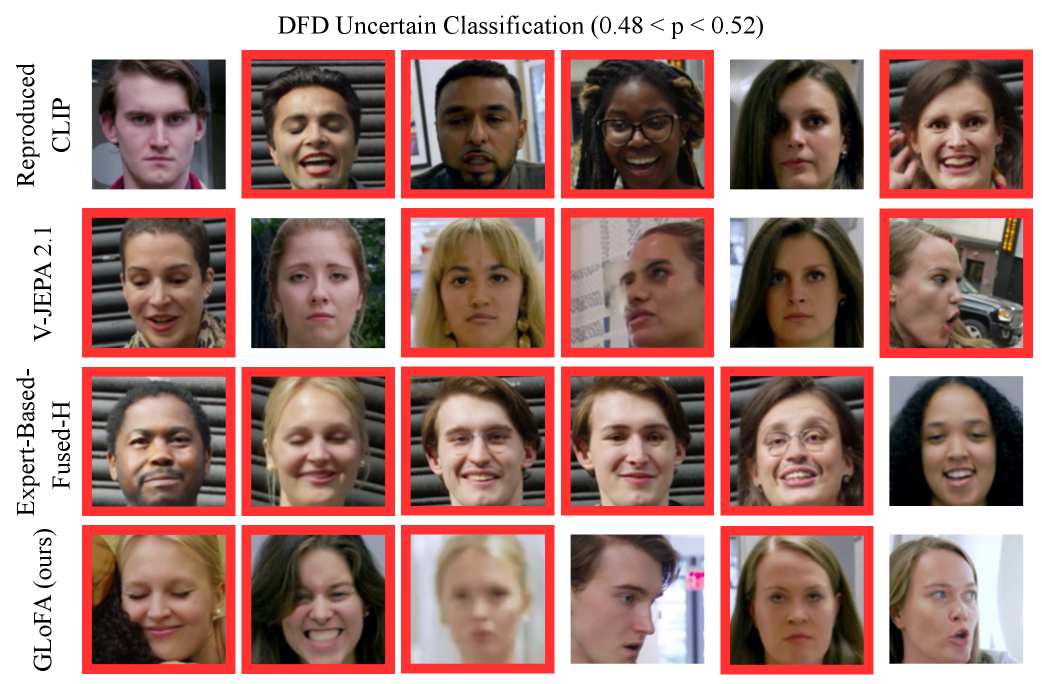}
        \caption{
        Random frame-level detection examples from the DFD dataset \cite{dufour-et-al_2019}. “Reproduced CLIP” denotes GenD with CLIP as the visual backbone, while “V-JEPA 2.1” denotes GenD with V-JEPA 2.1 as the visual backbone. The threshold is set to 0.5$\pm$0.02. Fake examples are indicated by red bounding boxes; the remaining examples are real.}
        \label{fig:uncertain_DFD}
    \end{figure}
    
    \begin{figure}[!ht]
        \centering
        \includegraphics[width=0.75\textwidth]{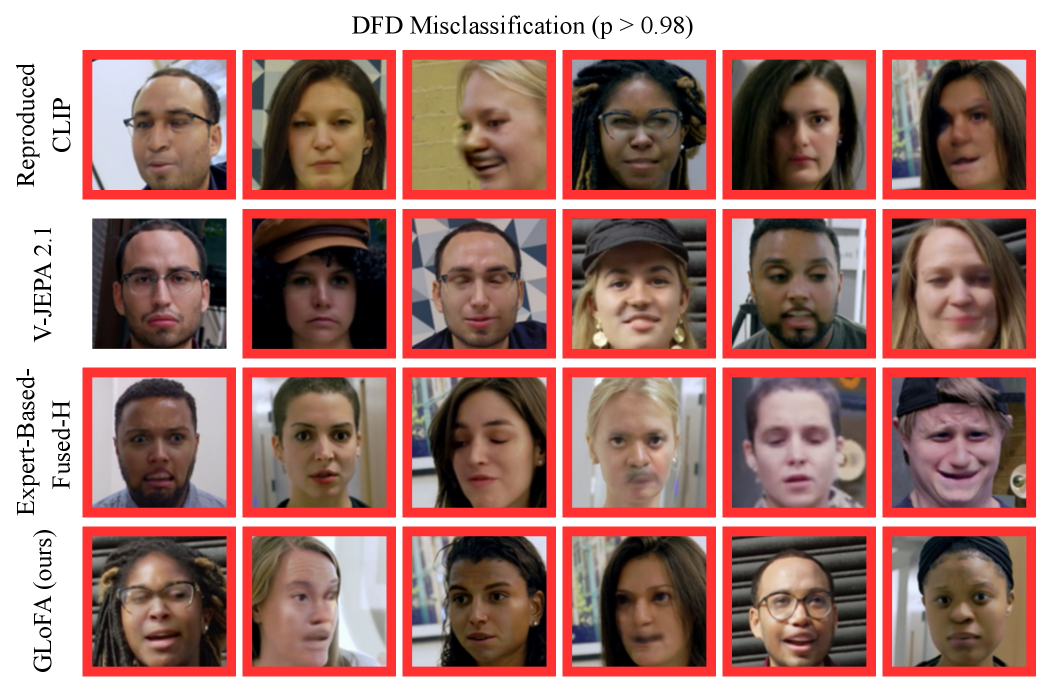}
        \caption{
        Random false frame-level detection examples from the DFD dataset \cite{dufour-et-al_2019}. “Reproduced CLIP” denotes GenD with CLIP as the visual backbone, while “V-JEPA 2.1” denotes GenD with V-JEPA 2.1 as the visual backbone. The threshold is set to 0.98. Fake examples are indicated by red bounding boxes; the remaining examples are real.}
        \label{fig:misclassification_DFD}
    \end{figure}
    
\clearpage
\section{User Study}
\label{app3}
    \begin{figure}[!ht]
    \centering
    \includegraphics[width=\smartfigwidth]{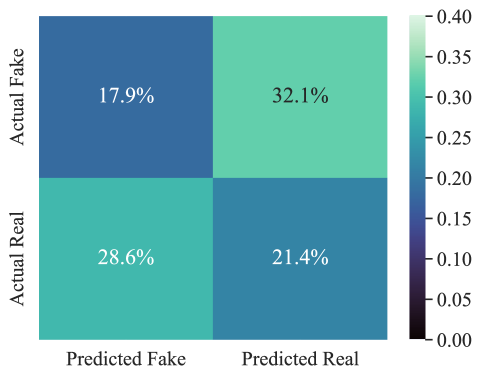}
        \caption{Aggregated confusion matrix for human frame-level classification on CDFv2. Rows represent the actual class, and columns represent the predicted class. Percentages are computed across all responses from 30 participants, each of whom classified 100 frames comprising 50 fake and 50 real examples.}
        \label{fig:survey}
    \end{figure}
    
    We conducted a human-perception study with a convenience sample of 30 participants. Each participant classified 100 randomly selected frames from CDFv2 \cite{li-et-al_2020}, comprising 50 fake and 50 real frames. All participants evaluated the same set of 100 frames. Participants were shown each frame individually and asked to classify it as fake or real without access to model predictions. Figure~\ref{fig:survey} presents the aggregated confusion matrix across all participant responses. The resulting accuracy was 39.3\%, calculated as the proportion of correct predictions, $(TP+TN)/N$.
    
\end{document}